\documentclass{article}
\usepackage{iclr2027_conference,times}
\newcommand{\GptAdam}{1.496}
\newcommand{\GptAdamSd}{0.003}
\newcommand{\GptAdamLr}{$10^{-3}$}

\newcommand{\GptAdamWd}{1}

\newcommand{\GptAdamZ}{8.4}
\newcommand{\QAdamGap}{0.025}
\newcommand{\QAdamKurt}{$0.61$}
\newcommand{\GptGa}{1.451}

\newcommand{\GptTen}{1.448}
\newcommand{\GptTenSd}{0.001}

\newcommand{\GptTenTau}{1}

\newcommand{\GptTenZ}{3.5}
\newcommand{\QTenGap}{0.006}
\newcommand{\QTenKurt}{$-1.22$}
\newcommand{\GptInf}{1.752}

\newcommand{\GptInfZ}{25.4}
\newcommand{\QInfGap}{0.054}
\newcommand{\QInfKurt}{$2.24$}
\newcommand{\GptSgd}{1.595}

\newcommand{\GptRow}{1.445}

\newcommand{\GptRowZ}{4.0}
\newcommand{\QRowGap}{0.008}
\newcommand{\QRowKurt}{$-1.20$}
\newcommand{\GptClip}{1.442}

\newcommand{\GptClipCap}{3}

\newcommand{\DGptTen}{$-0.048$}
\newcommand{\DGptTenCI}{$[-0.056, -0.040]$}

\newcommand{\DGptRowCI}{$[-0.069, -0.034]$}

\newcommand{\DGptClipCI}{$[-0.065, -0.042]$}
\newcommand{\CfAdam}{87.9}
\newcommand{\CfAdamSd}{0.1}

\newcommand{\CfAdamZ}{8.5}
\newcommand{\CfGa}{87.3}

\newcommand{\CfTen}{88.0}
\newcommand{\CfTenSd}{0.2}

\newcommand{\CfTenTau}{2}

\newcommand{\CfTenZ}{3.8}
\newcommand{\CfInf}{87.0}

\newcommand{\CfSgd}{86.9}

\newcommand{\CfRow}{88.4}
\newcommand{\CfRowSd}{0.0}

\newcommand{\CfClip}{88.4}

\newcommand{\DCfTen}{$+0.1$}
\newcommand{\DCfTenCI}{$[-0.3, +0.5]$}

\newcommand{\DCfRowCI}{$[+0.2, +0.8]$}

\newcommand{\DCfClipCI}{$[+0.3, +0.8]$}
\newcommand{\SstAdam}{90.5}

\newcommand{\SstAdamLr}{$5\cdot10^{-5}$}

\newcommand{\SstTen}{87.8}

\newcommand{\SstInf}{88.4}

\newcommand{\SstRow}{90.3}

\newcommand{\SstRowLr}{$10^{-5}$}

\newcommand{\SstInfRow}{89.6}

\newcommand{\SstClip}{90.8}
\newcommand{\SstClipSd}{0.3}

\newcommand{\SstClipCap}{1}

\newcommand{\DSstClip}{$+0.3$}
\newcommand{\DSstClipCI}{$[-0.5, +1.1]$}
\newcommand{\SstDivLr}{$5\cdot10^{-5}$ and $10^{-4}$}
\newcommand{\GptAdamDefWd}{0.1}
\newcommand{\GptAdamDefLr}{$10^{-3}$}
\newcommand{\GptAdamDef}{1.522}
\newcommand{\QAdamDefKurt}{$0.00$}
\newcommand{\QAdamDefGap}{0.034}
\newcommand{\GptAdamDefZ}{6.9}
\newcommand{\GptAdamEarlyStop}{1.496}
\newcommand{\GptAdamOverfitLr}{$2\cdot10^{-3}$}

\newcommand{\AblGptWins}{4}
\newcommand{\AblGptN}{4}
\newcommand{\AblGptLoLr}{$10^{-3}$}
\newcommand{\AblGptHiLr}{$8\cdot10^{-3}$}
\newcommand{\AblCfWins}{4}
\newcommand{\AblCfN}{4}
\newcommand{\AblCfLoLr}{$10^{-3}$}
\newcommand{\AblCfHiLr}{$3\cdot10^{-2}$}
\newcommand{\AblGptInfLoLr}{$10^{-3}$}
\newcommand{\GptGaWdNote}{0.1}
\newcommand{\SstDivOneLr}{$5\cdot10^{-5}$}
\newcommand{\SstClipAtAdamLr}{89.0}
\newcommand{\SstClipDivLr}{$10^{-4}$}

\newcommand{\CgGptGw}{1.679}

\newcommand{\CgGptGwLr}{$10^{-3}$}
\newcommand{\CgGptGwWd}{0.1}
\newcommand{\CgGptGwTau}{1}

\newcommand{\CgGptAwLr}{$10^{-3}$}
\newcommand{\CgGptAwWd}{3}

\newcommand{\CgGptDAw}{$+0.001$}
\newcommand{\CgGptDAwCI}{$[-0.013, +0.015]$}

\newcommand{\CgGptDSgCI}{$[-0.126, -0.108]$}

\newcommand{\CgGptNg}{2.925}
\newcommand{\CgGptDNg}{$-1.246$}
\newcommand{\CgGptDNgCI}{$[-1.333, -1.159]$}

\newcommand{\CgNgN}{8}

\newcommand{\CgQGwGap}{0.007}
\newcommand{\CgQGwKurt}{$-1.17$}
\newcommand{\CgQGwZ}{4.5}

\newcommand{\CgQAwGap}{0.031}
\newcommand{\CgQAwKurt}{$2.78$}
\newcommand{\CgQAwZ}{14.8}

\newcommand{\CgQNgGap}{0.076}

\newcommand{\CgQNgZ}{30.1}

\newcommand{\CgCfGwLr}{$10^{-2}$}
\newcommand{\CgCfGwWd}{0.05}
\newcommand{\CgCfGwTau}{2}

\newcommand{\CgCfAwLr}{$6\cdot10^{-2}$}
\newcommand{\CgCfAwWd}{0.05}

\newcommand{\CgCfDAw}{$+0.01$}
\newcommand{\CgCfDAwCI}{$[-0.23, +0.25]$}

\newcommand{\CgCfDSgCI}{$[+1.02, +1.68]$}

\newcommand{\CgCfDNg}{$+0.79$}
\newcommand{\CgCfDNgCI}{$[+0.43, +1.16]$}

\newcommand{\CgSstGwLr}{$2\cdot10^{-5}$}
\newcommand{\CgSstGwWd}{0.01}
\newcommand{\CgSstGwTau}{2}

\newcommand{\CgSstAwSd}{0.72}
\newcommand{\CgSstAwLr}{$5\cdot10^{-5}$}
\newcommand{\CgSstAwWd}{0.03}

\newcommand{\CgSstDAw}{$-0.67$}
\newcommand{\CgSstDAwCI}{$[-1.52, +0.17]$}

\newcommand{\CgSstDSgCI}{$[+2.05, +3.60]$}

\newcommand{\CgSstDNg}{$+0.13$}
\newcommand{\CgSstDNgCI}{$[-0.81, +1.06]$}

\newcommand{\CgSstQGwKurt}{$39.61$}
\newcommand{\CgSstQGwZ}{226.5}

\newcommand{\ConfRows}{GPT loss $\downarrow$ & 1.679{\scriptsize$\pm$0.010} & 1.678{\scriptsize$\pm$0.014} & 1.796{\scriptsize$\pm$0.010} & $+0.001$ $[-0.013, +0.015]$ & $-0.117$ $[-0.126, -0.108]$ \\
CIFAR-10 $\uparrow$ & 87.78{\scriptsize$\pm$0.26} & 87.77{\scriptsize$\pm$0.27} & 86.44{\scriptsize$\pm$0.17} & $+0.01$ $[-0.23, +0.25]$ & $+1.35$ $[+1.02, +1.68]$ \\
SST-2 $\uparrow$ & 89.81{\scriptsize$\pm$0.74} & 90.48{\scriptsize$\pm$0.72} & 86.98{\scriptsize$\pm$0.48} & $-0.67$ $[-1.52, +0.17]$ & $+2.82$ $[+2.05, +3.60]$ \\}
\newcommand{\CgSeeds}{8}
\newcommand{\MemGptAw}{24.9}
\newcommand{\MemGptGw}{12.4}
\newcommand{\MemGptParams}{12.4}
\newcommand{\MemCfAw}{4.3}
\newcommand{\MemCfGw}{2.1}
\newcommand{\MemCfParams}{2.1}
\newcommand{\MemSstAw}{510.8}
\newcommand{\MemSstGw}{255.4}
\newcommand{\MemSstParams}{255.4}
\def\CgPlotGptAw{(-0.0011,1) +- (0.0136,0)}
\def\CgPlotGptSg{(0.1173,2) +- (0.0090,0)}
\def\CgPlotCfAw{(0.0137,1) +- (0.2394,0)}
\def\CgPlotCfSg{(1.3500,2) +- (0.3264,0)}
\def\CgPlotSstAw{(-0.6737,1) +- (0.8413,0)}
\def\CgPlotSstSg{(2.8240,2) +- (0.7772,0)}
\newcommand{\MainRows}{AdamW & 2 & 1.496{\scriptsize$\pm$0.003} & 87.9{\scriptsize$\pm$0.1} & 90.5{\scriptsize$\pm$0.3} \\
SGD with momentum & 1 & 1.595{\scriptsize$\pm$0.008} & 86.9{\scriptsize$\pm$0.2} & -- \\
Gaussian multiplier on AdamW & 2 & 1.451{\scriptsize$\pm$0.003} & 87.3{\scriptsize$\pm$0.3} & 90.7{\scriptsize$\pm$0.6} \\
Per-tensor, no Gaussian ($\tau=\infty$) & 1 & 1.752{\scriptsize$\pm$0.058} & 87.0{\scriptsize$\pm$0.1} & 88.4{\scriptsize$\pm$0.1} \\
GaussW, per-tensor & 1 & 1.448{\scriptsize$\pm$0.001} & 88.0{\scriptsize$\pm$0.2} & 87.8{\scriptsize$\pm$0.4} \\
Per-row, no Gaussian ($\tau=\infty$) & 1 & -- & -- & 89.6{\scriptsize$\pm$0.8} \\
GaussW, per-row & 1 & 1.445{\scriptsize$\pm$0.006} & 88.4{\scriptsize$\pm$0.0} & 90.3{\scriptsize$\pm$0.5} \\
GaussW, per-row, step cap & 1 & \textbf{1.442{\scriptsize$\pm$0.006}} & \textbf{88.4{\scriptsize$\pm$0.1}} & \textbf{90.8{\scriptsize$\pm$0.3}} \\}
\newcommand{\BudgetRows}{AdamW & 12 & 5 & 3 \\
SGD with momentum & 4 & 3$^\dagger$ & -- \\
Gaussian multiplier on AdamW & 8 & 6$^\dagger$ & 3 \\
Per-tensor, no Gaussian ($\tau=\infty$) & 4 & 4 & 3$^\dagger$ \\
GaussW, per-tensor & 10 & 8 & 3$^\dagger$ \\
Per-row, no Gaussian ($\tau=\infty$) & -- & -- & 2$^\dagger$ \\
GaussW, per-row & 2$^\dagger$ & 2$^\dagger$ & 4$^\dagger$ \\
GaussW, per-row, step cap & 2$^\dagger$ & 2$^\dagger$ & 6$^\dagger$ \\}
\newcommand{\NSeeds}{2/3}
\def\CurveAdam{(150,2.464) (300,2.175) (450,1.955) (600,1.817) (750,1.725) (900,1.666) (1050,1.623) (1200,1.586) (1350,1.562) (1500,1.546) (1650,1.529) (1800,1.518) (1950,1.510) (2100,1.507) (2250,1.504) (2400,1.500) (2550,1.499) (2700,1.497) (2850,1.496) (3000,1.496)}

\def\CurveTen{(150,2.480) (300,2.049) (450,1.799) (600,1.694) (750,1.637) (900,1.613) (1050,1.581) (1200,1.562) (1350,1.550) (1500,1.534) (1650,1.515) (1800,1.498) (1950,1.492) (2100,1.486) (2250,1.472) (2400,1.469) (2550,1.462) (2700,1.454) (2850,1.450) (3000,1.448)}
\def\CurveInf{(150,2.467) (300,1.976) (450,1.837) (600,1.745) (750,1.682) (900,1.639) (1050,1.618) (1200,1.608) (1350,1.591) (1500,1.594) (1650,1.596) (1800,1.605) (1950,1.619) (2100,1.648) (2250,1.673) (2400,1.705) (2550,1.728) (2700,1.743) (2850,1.751) (3000,1.752)}

\def\CurveAdamDef{(150,2.460) (300,2.166) (450,1.935) (600,1.782) (750,1.691) (900,1.634) (1050,1.601) (1200,1.568) (1350,1.555) (1500,1.537) (1650,1.526) (1800,1.522) (1950,1.522) (2100,1.522) (2250,1.520) (2400,1.521) (2550,1.521) (2700,1.523) (2850,1.522) (3000,1.522)}
\def\SweepGptAdam{(0.0005,1.578) (0.001,1.496) (0.002,1.822) (0.004,1.962) (0.008,2.698)}
\def\SweepGptTen{(0.00025,1.556) (0.0005,1.464) (0.001,1.448) (0.002,1.496) (0.004,1.526) (0.008,1.862)}
\def\SweepGptRow{(0.0005,1.471) (0.001,1.445)}
\def\SweepGptInf{(0.001,2.117) (0.002,1.752) (0.004,2.479) (0.008,2.604)}
\def\SweepCfAdam{(0.001,84.215) (0.003,86.160) (0.01,87.045) (0.03,87.893) (0.1,87.775)}
\def\SweepCfTen{(0.001,85.900) (0.003,86.940) (0.01,88.007) (0.03,86.845)}
\def\SweepCfRow{(0.003,87.535) (0.01,88.383)}
\def\SweepCfInf{(0.001,85.675) (0.003,86.455) (0.01,86.973) (0.03,84.400)}
\def\CfCurveAdam{(1,44.860) (2,56.980) (3,63.823) (4,73.097) (5,73.560) (6,77.120) (7,81.203) (8,85.947) (9,87.653) (10,87.893)}
\def\CfCurveRow{(1,45.507) (2,62.833) (3,63.763) (4,74.013) (5,75.377) (6,81.407) (7,84.273) (8,86.567) (9,88.280) (10,88.383)}
\def\CfCurveInf{(1,53.070) (2,62.160) (3,65.260) (4,73.900) (5,79.120) (6,81.943) (7,84.007) (8,85.817) (9,86.813) (10,86.973)}
\def\CfCurveSgd{(1,53.447) (2,58.593) (3,61.660) (4,67.470) (5,72.633) (6,75.563) (7,81.007) (8,84.880) (9,86.637) (10,86.947)}
\def\SstCurveAdam{(105,82.913) (210,87.080) (315,87.194) (420,88.800) (525,89.182) (630,87.653) (735,89.755) (840,89.794) (945,89.220) (1050,90.023) (1155,89.832) (1260,89.908) (1365,90.673) (1470,90.176) (1575,90.252) (1680,90.329) (1785,90.252) (1890,90.482) (1995,90.482) (2100,90.520)}
\def\SstCurveRow{(105,83.333) (210,85.130) (315,86.047) (420,87.424) (525,88.303) (630,87.385) (735,88.876) (840,88.456) (945,88.685) (1050,89.373) (1155,89.450) (1260,89.794) (1365,89.832) (1470,89.908) (1575,90.291) (1680,90.099) (1785,90.405) (1890,90.558) (1995,90.252) (2100,90.291)}
\def\SstCurveRowDiv{(105,76.376) (210,79.759) (315,64.851) (420,68.291) (525,64.736) (630,64.736) (735,50.917) (840,50.917) (945,50.917) (1050,50.917) (1155,50.917) (1260,50.917) (1365,50.917) (1470,50.917) (1575,50.917) (1680,50.917) (1785,50.917) (1890,50.917) (1995,50.917) (2100,50.917)}
\def\SstCurveClip{(105,84.060) (210,84.576) (315,86.296) (420,86.984) (525,85.608) (630,85.436) (735,87.328) (840,87.156) (945,85.665) (1050,87.672) (1155,86.697) (1260,88.131) (1365,89.220) (1470,88.991) (1575,89.106) (1680,88.761) (1785,89.163) (1890,89.220) (1995,89.048) (2100,89.048)}
\newcommand{\TwLmN}{8}
\newcommand{\TwLmP}{0.734}
\newcommand{\TwLmAw}{0.690}
\newcommand{\TwLmDAw}{$+0.044$}
\newcommand{\TwLmDAwCI}{$[+0.036, +0.052]$}
\newcommand{\TwLmPTrain}{0.737}
\newcommand{\TwLmAwTrain}{0.690}

\newcommand{\TwLmAwLr}{$4\cdot10^{-3}$}
\newcommand{\ThFamN}{24}
\newcommand{\ThAwN}{24}

\newcommand{\FoGptDAw}{$+0.033$}
\newcommand{\FoGptDAwCI}{$[+0.025, +0.041]$}

\newcommand{\FoGptPDAw}{$+0.017$}
\newcommand{\FoGptPDAwCI}{$[+0.003, +0.030]$}
\newcommand{\FoGptCLr}{$2.5\cdot10^{-4}$}

\newcommand{\FoCfDAw}{$+0.59$}
\newcommand{\FoCfDAwCI}{$[+0.40, +0.79]$}

\newcommand{\FoCfPDAwCI}{$[-0.14, +0.40]$}
\newcommand{\FoCfCLr}{$10^{-2}$}

\newcommand{\FoSstDAw}{$+0.16$}
\newcommand{\FoSstDAwCI}{$[-0.22, +0.53]$}

\newcommand{\FoSstPDAw}{$-0.73$}
\newcommand{\FoSstPDAwCI}{$[-1.40, -0.06]$}

\newcommand{\FoSstCSlow}{5.5}

\newcommand{\FoLmDAw}{$+0.036$}
\newcommand{\FoLmDAwCI}{$[+0.031, +0.041]$}

\newcommand{\FoLmDP}{$-0.032$}
\newcommand{\FoLmDPCI}{$[-0.037, -0.027]$}
\newcommand{\FoLmPDAw}{$+0.068$}
\newcommand{\FoLmPDAwCI}{$[+0.064, +0.071]$}

\newcommand{\FoLmAwTrain}{0.664}
\newcommand{\FoLmPTrain}{0.733}
\newcommand{\FoLmCTrain}{0.700}

\newcommand{\FoSeeds}{8}
\newcommand{\FoRows}{GPT loss $\downarrow$ & 1.672 & 1.689 & 1.705 & 1.806 & $+0.033$ $[+0.025, +0.041]$ & $-0.101$ $[-0.115, -0.086]$ \\
CIFAR-10 $\uparrow$ & 87.63 & 87.76 & 88.22 & 87.68 & $+0.59$ $[+0.40, +0.79]$ & $+0.54$ $[+0.31, +0.78]$ \\
SST-2 $\uparrow$ & 90.32 & 89.59 & 90.48 & 90.48 & $+0.16$ $[-0.22, +0.53]$ & $0.00$ $[-0.37, +0.37]$ \\
LM loss $\downarrow$ & 0.663 & 0.731 & 0.699 & 0.817 & $+0.036$ $[+0.031, +0.041]$ & $-0.118$ $[-0.127, -0.108]$ \\}

\usepackage[colorlinks=true,linkcolor=blue!60!black,citecolor=blue!60!black,urlcolor=blue!60!black]{hyperref}
\usepackage{url}
\usepackage{booktabs}
\usepackage{amsmath}
\usepackage{amssymb}
\usepackage{microtype}
\usepackage[capitalise,noabbrev]{cleveref}
\usepackage{pgfplots}\pgfplotsset{compat=1.17}\usepgfplotslibrary{groupplots}
\pgfplotsset{gw/.style={grid=major, grid style={gray!20}, tick label style={font=\scriptsize}, label style={font=\small},
  title style={font=\small}, legend style={font=\scriptsize, draw=none, fill=none}, every axis plot/.append style={thick}},
  adam/.style={orange!80!black, mark=square}, row/.style={blue!70!black, mark=*}, ten/.style={cyan!60!black, mark=diamond*},
  inf/.style={red!60!black, mark=triangle}, sgd/.style={gray, mark=o, dashed}, clip/.style={green!50!black, mark=none}}

\newcommand{\R}{\mathbb{R}}
\newcommand{\RMS}{\operatorname{RMS}}
\newcommand{\clip}{\operatorname{clip}}
\newcommand{\gt}{g_\tau}
\newcommand{\muW}{\mu_W}
\newcommand{\sigW}{\sigma_W}

\title{GaussW: Momentum with Per-Weight Step Sizes\\from the Weight Distribution}
\author{Muhammad Irfan \\
Independent Researcher \\
\texttt{virtuoso.irfan@gmail.com} \\
Code: \url{https://github.com/mirfan899/gaussw-optimizer}}
\iclrfinalcopy

\begin{document}
\maketitle
\lhead{Preprint} 

\begin{abstract}
Adaptive optimizers set each weight's step size from a second-moment estimate of its gradient. We study a
different signal: the weight's own position in its tensor. GaussW keeps a single momentum buffer, normalises the
momentum to unit root-mean-square per tensor or per row, and multiplies each coordinate's step by a Gaussian of the
weight's z-score, $\exp(-z^2/2\tau^2)$, applied only to steps that move the weight away from the tensor mean.
Without the Gaussian, GaussW reduces to normalised momentum SGD, which gives a direct ablation. In exploratory runs whose
settings were chosen on the reported metric, per-tensor GaussW reaches a validation loss of \GptTen{} on a small
character-level GPT against \GptAdam{} for AdamW tuned over learning rate and weight decay, and ties it on CIFAR-10
(\CfTen\% against \CfAdam\%). A confirmation fixed in advance, with settings chosen on held-out data and \CgSeeds{}
fresh seeds, does not reproduce an advantage over AdamW: the 95\% intervals of the paired difference include zero on all three
tasks (GPT loss \CgGptDAw, CIFAR-10 \CgCfDAw{} points, SST-2 \CgSstDAw{} points), while GaussW beats SGD with momentum on all three. It
keeps half of AdamW's optimizer state, which we measure. When training from scratch, removing the Gaussian makes
GaussW worse at every learning rate tested, and a pre-registered \CgNgN{}-seed ablation confirms this on both from-scratch tasks. GaussW keeps weight distributions close to their initialisation, with smaller maximum z-scores
and a smaller loss increase under 4-bit quantization. Fine-tuning DistilBERT diverges at AdamW's preferred learning
rate unless each coordinate's step is capped. On a language model trained in a single pass over its data, where
overfitting cannot help, AdamW is better than GaussW (test loss difference \TwLmDAw, interval \TwLmDAwCI). A variant with
gradient pre-normalisation and median-based z-scores, chosen on held-out data and tested under a second pre-registration
on \FoSeeds{} further seeds, is better than AdamW on CIFAR-10 (\FoCfDAw{} points) but worse than AdamW on the GPT and on the
language model, and tied on SST-2; on those seeds GaussW itself is also behind AdamW on the GPT and SST-2. No version
of GaussW we tested is better than AdamW overall. All results are from small models with \NSeeds{} seeds (exploratory) or \CgSeeds{} seeds (confirmation); we state where
the tuning budgets of the methods differ.
\end{abstract}

\section{Introduction}
Adam and AdamW~\citep{kingma2015adam,loshchilov2019decoupled} give every coordinate its own step size from a running
estimate of the squared gradient. This costs a second state buffer as large as the model, and the step a weight
receives does not depend on the weight's value. Outlier features, activations far larger than the rest of their
channel, are a known obstacle to low-bit quantization~\citep{dettmers2022llmint8,bondarenko2023quantizable}, and adaptive
per-coordinate gradient scaling as in Adam has been linked to their emergence~\citep{park2025outlier}. GaussW acts on the
weights themselves, damping steps that move a weight outward.

Many optimizers already reduce Adam's state, either by sharing second-moment statistics across blocks of parameters
(Adafactor, SM3, NovoGrad, Adam-mini) or by dropping them and normalising the update per layer or per neuron (LARS,
LAMB, Nero, normalised SGD, SWAN, Scion); we review them in \cref{sec:related}. GaussW belongs to the second family:
its normalisation is that of normalised momentum SGD, applied per tensor or per row. What it adds is a per-coordinate
step multiplier computed from the \emph{weights} rather than the gradients: a Gaussian of each weight's z-score within
its tensor, applied only to steps that move the weight outward. Our contributions are:
\begin{itemize}
  \item the outward-only Gaussian step multiplier, which damps the growth of outlying weights without freezing them,
        as a component that can be switched off ($\tau=\infty$) to recover normalised momentum SGD exactly
        (\cref{sec:method});
  \item a controlled evaluation on training from scratch and fine-tuning against AdamW, SGD with momentum and the
        ablation without the Gaussian, reporting each method's tuning budget and confidence intervals,
        and a confirmation with settings, seeds and allowed claims fixed in advance (\cref{sec:exp,sec:confirm}); when training from scratch, the Gaussian improves normalised momentum at every learning
        rate tested;
  \item a negative result on a one-pass language model without overfitting, where AdamW is better than GaussW and
        than a variant built to close the gap, tested under a second pre-registration (\cref{sec:variant});
  \item a failure analysis of fine-tuning, where normalisation lets a few coordinates take steps much larger than
        $\eta$, and a per-coordinate step cap that removes the divergence (\cref{sec:finetune}).
\end{itemize}

\section{Method}
\label{sec:method}
\paragraph{Notation.} Let $W\in\R^{p\times q}$ be one parameter tensor (each weight matrix and bias vector is treated
separately) with entries $w_i$ and gradient $G_t$ at step $t$. We write $\muW$ and $\sigW$ for the mean and standard
deviation of the entries of $W$, $\beta\in[0,1)$ for the momentum coefficient, $\eta_t$ for the learning rate at step
$t$ (warm-up followed by cosine decay), $\lambda$ for the decoupled weight decay, $\epsilon=10^{-8}$ for a numerical
constant, $\tau>0$ for the width of the Gaussian and $c>0$ for an optional step cap. A \emph{group} $\mathcal{G}$ is
either the whole tensor (\emph{per-tensor}) or one output row (\emph{per-row}); $|\mathcal{G}|$ is its number of
entries and $\RMS_{\mathcal{G}}(x)=(|\mathcal{G}|^{-1}\sum_{i\in\mathcal{G}}x_i^2)^{1/2}$. Unless noted otherwise,
``per-row GaussW'' in our experiments refers to per-row momentum normalisation ($\mathcal{G}$ = row) combined with
tensor-wide weight z-scores.

\begin{figure}[t]
  \centering
  \begin{tikzpicture}
    \begin{axis}[gw, width=0.5\linewidth, height=4.2cm, xlabel={weight z-score $z$}, ylabel={multiplier $g_\tau(z)$},
      domain=-5:5, samples=101, ymin=0, ymax=1.08, legend pos=outer north east, legend cell align=left]
      \addplot[gray, dashed, mark=none] {1}; \addlegendentry{$\tau=\infty$ (no Gaussian)}
      \addplot[orange!80!black, mark=none] {exp(-x^2/8)}; \addlegendentry{$\tau=2$}
      \addplot[blue!70!black, mark=none] {exp(-x^2/2)}; \addlegendentry{$\tau=1$}
    \end{axis}
  \end{tikzpicture}
  \caption{The step multiplier $g_\tau$ of \cref{eq:mult}. A weight at $z=3$ keeps $g_1(3)\approx1.1\%$ of an outward
  step and $g_2(3)\approx32\%$. Steps toward the tensor mean are not damped ($s_i=1$).}
  \label{fig:scale}
\end{figure}
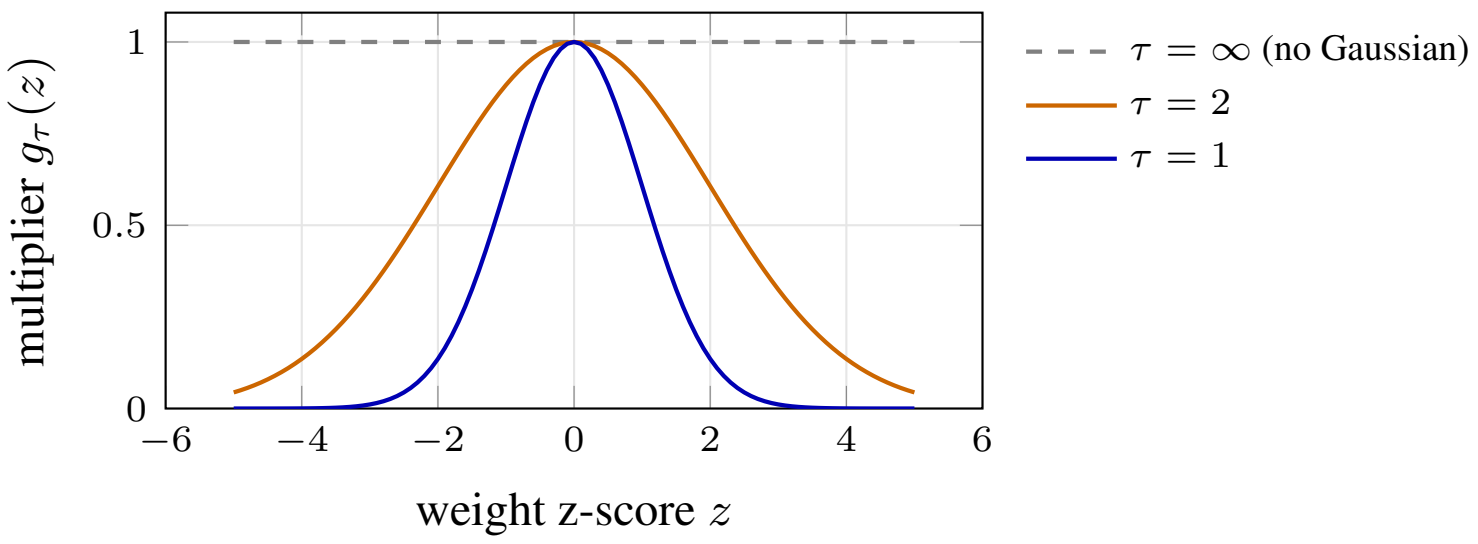

\paragraph{Update.} GaussW keeps one buffer $M_t$ of the shape of $W$. Each step computes a normalised direction
\begin{equation}
  M_t=\beta M_{t-1}+(1-\beta)G_t,\qquad \hat M_t=\frac{M_t}{1-\beta^t},\qquad
  d_i=\frac{\hat m_i}{\RMS_{\mathcal{G}(i)}(\hat M_t)+\epsilon},
  \label{eq:dir}
\end{equation}
where $\mathcal{G}(i)$ is the group containing coordinate $i$, and optionally caps it, $d_i\leftarrow\clip(d_i,-c,c)$
(which shrinks the effective RMS below 1 when coordinates saturate the cap).
The step multiplier of coordinate $i$ depends on the weight's z-score $z_i=(w_i-\muW)/\sigW$ (always computed over
the whole tensor) and on the direction of the step:
\begin{equation}
  \gt(z)=\exp\!\Big(-\frac{z^2}{2\tau^2}\Big),\qquad
  s_i=\begin{cases}\gt(z_i) & \text{if } -d_i\,(w_i-\muW)>0,\\
  1 & \text{otherwise,}\end{cases}
  \label{eq:mult}
\end{equation}
that is, only steps that move $w_i$ away from $\muW$ are damped.
The weight is then updated with decoupled weight decay:
\begin{equation}
  w_i\leftarrow(1-\eta_t\lambda)\,w_i-\eta_t\,s_i\,d_i .
  \label{eq:step}
\end{equation}
At $\tau=\infty$, $s_i\equiv1$ and \cref{eq:step} is normalised momentum SGD~\citep{cutkosky2020momentum} with
per-group normalisation; our unit tests check this identity. \Cref{fig:scale} plots $\gt$.

\paragraph{Outward-only damping.} Damping every step of an outlier has a failure mode: as the bulk of a tensor
converges, $\sigW$ shrinks, the remaining large weights get ever larger $|z_i|$ and stop moving in either direction.
Damping only outward steps slows growth while leaving the way back open. It does not bound $|z_i|$: $\muW$ and $\sigW$
change during training, and an outward step is damped, not removed, so outliers can still grow (\cref{sec:quant}).

\paragraph{Properties.} \emph{Memory:} GaussW keeps one persistent buffer per parameter ($M_t$), half of Adam's two
buffers ($M_t, V_t$). For a $P$-parameter model, this cuts static weights+gradients+optimizer memory from $4P$ to $3P$
elements ($-25\%$) in pure fp32 training, and from $16P$ to $12P$ bytes ($-25\%$ total static memory, or $-33\%$ of the
fp32 master-and-optimizer footprint) in mixed-precision training with bf16/fp16 weights and gradients plus fp32 master
weights. In an unfused PyTorch step, computing $d$, $z$ and $s$ allocates temporary tensors of the shape of the active
parameter tensor $W$; our implementation uses in-place normalisation, clamping and Gaussian scaling to limit peak
transient allocations to the current tensor's working buffers, whereas a fused kernel (like PyTorch's fused AdamW) can
keep these intermediates in registers. We measure persistent optimizer state (\cref{sec:confirm}), not peak GPU memory
including activations or wall-clock time. \emph{Extra work per step:} a tensor mean and standard deviation, a group RMS
and an elementwise exponential. \emph{Step size:} since
$\RMS_{\mathcal{G}}(d)\le1$, a single coordinate satisfies $|d_i|\le\sqrt{|\mathcal{G}|}$, so without a cap one weight
can move by up to $\eta_t\sqrt{|\mathcal{G}|}$ when its gradient dominates its group; Adam's step is about $\eta_t$
per coordinate. The cap $c$ bounds every step by $c\,\eta_t$ (\cref{sec:finetune}).

\section{Related work}
\label{sec:related}
\textbf{Memory-efficient adaptive methods.} Adafactor~\citep{shazeer2018adafactor} factorises Adam's second moment
and clips the update's RMS per tensor; SM3~\citep{anil2019memory} shares second-moment statistics across covers of the
parameters; NovoGrad~\citep{ginsburg2019stochastic} keeps one second-moment scalar per layer; Adam-mini~\citep{zhang2025adammini}
keeps one per Hessian-informed block and halves Adam's state. These keep gradient statistics at coarser granularity;
GaussW keeps none beyond the momentum. \textbf{Normalised and stateless updates.} Normalised SGD with
momentum~\citep{cutkosky2020momentum} is GaussW at $\tau=\infty$ with a single group. LARS and
LAMB~\citep{you2017large,you2020large} scale each layer's step by a weight-to-update norm ratio; Nero~\citep{liu2021learning}
normalises updates per neuron and constrains each neuron's weights, close to our per-row normalisation; Fromage and
Madam~\citep{bernstein2020distance,bernstein2020learning} use relative (multiplicative) updates whose size scales with
the weights; SWAN~\citep{ma2025swan} row-normalises and whitens the gradient and keeps no state; Scion~\citep{pethick2025training}
and Muon~\citep{jordan2024muon} take steps under per-layer operator norms. Lion~\citep{chen2023symbolic} takes the
sign of the momentum, which also bounds every coordinate's step by $\eta$. In all of these the step size of a
coordinate is uniform within its group or depends on the weight's \emph{magnitude} (Fromage, Madam); GaussW's
multiplier depends on the weight's position relative to its tensor's distribution and on the direction of the step.
PowerStep~\citep{lu2026powerstep} also keeps a single momentum buffer and applies the signed power $\operatorname{sign}(m)\,|m|^{\beta}$ to it element-wise, so a coordinate's step depends on its momentum magnitude only. FlashOptim~\citep{ortiz2026flashoptim} reduces memory by quantising the optimiser state of AdamW, SGD and Lion instead of removing buffers; this is orthogonal to GaussW, which removes the second moment. In the parts of these papers we read, the step of a weight does not depend on its position in its tensor's distribution.
\textbf{Weight constraints and outliers.} Weight decay shrinks all weights in proportion to their size and max-norm
constraints~\citep{srivastava2014dropout} cap each unit's norm. Kurtosis regularisation~\citep{shkolnik2020robust}
adds a loss term that flattens weight distributions, and outlier-safe pre-training~\citep{park2025outlier} replaces
Adam to avoid outlier features; GaussW acts through the update rule.

\section{Experiments}
\label{sec:exp}
\textbf{Tasks.} (i) A character-level GPT~\citep{vaswani2017attention} with 4 layers, width 256 and 4 heads (about 3M
parameters), trained from scratch on tiny-shakespeare~\citep{karpathy2015charrnn} (about 1M characters) for 3{,}000
steps (batch 64, context 256, gradient-norm clipping at 1). The model is large for the data and overfits under most
settings, so this task rewards regularisation as well as optimisation. (ii) A 5-layer CNN with batch normalisation on
CIFAR-10~\citep{krizhevsky2009learning}, 10 epochs with flips and crops. (iii) Fine-tuning
DistilBERT~\citep{sanh2019distilbert} on SST-2~\citep{socher2013recursive} for one epoch. All runs use linear warm-up
over 5\% of the steps and cosine decay. AdamW uses $\beta=(0.9,0.95)$ on the GPT and $(0.9,0.999)$ elsewhere; GaussW
and SGD use momentum $\beta=0.9$; biases and normalisation parameters get no weight decay.

\textbf{Tuning and selection.} Every method is tuned over learning rates, and we report the setting with the best mean
final metric over \NSeeds{} seeds; the metrics are measured on the validation set (GPT, SST-2) or the test set
(CIFAR-10), so all reported numbers are optimistically selected, for every method alike. The budgets are not equal
(\cref{tab:budget}). AdamW and per-tensor GaussW are tuned over comparable learning-rate grids; AdamW additionally
over weight decay $\lambda\in\{0.1,0.3,1.0\}$ on the GPT, and GaussW additionally over $\tau\in\{1,2\}$ on the GPT and CIFAR-10 ($\tau=2$ on SST-2; fixed
$\lambda=0.1$ on the GPT, $0.05$ on CIFAR-10, $0.01$ on SST-2, as for AdamW on the last two). The per-row and
step-cap variants were run only near the per-tensor optimum, often at one or two learning rates, so their best
setting is at the edge of a small grid; the cap $c\in\{1,3\}$ is a further hyperparameter. SGD was not run on SST-2.
We therefore treat per-tensor GaussW as the main comparison with AdamW.

\begin{table}[t]
  \centering
  \caption{Final metric of each optimizer at its best setting (mean $\pm$ sample std over \NSeeds{} seeds; best in
  bold). ``State'' is the number of optimizer buffers per parameter. GPT: validation loss ($\downarrow$); CIFAR-10 and
  SST-2: accuracy in \% ($\uparrow$). --: not run (SGD on SST-2 is evaluated in \cref{tab:confirm}).}
  \label{tab:main}
  \small
  \begin{tabular}{lcccc}
    \toprule
    Optimizer & State & GPT loss $\downarrow$ & CIFAR-10 $\uparrow$ & SST-2 $\uparrow$ \\
    \midrule
    \MainRows
    \bottomrule
  \end{tabular}
\end{table}

\begin{table}[t]
  \centering
  \caption{Tuning budget: number of settings (learning rate $\times$ other hyperparameters), each run with \NSeeds{}
  seeds. $^\dagger$: the best learning rate is at the edge of the variant's grid, or only one learning rate was run.}
  \label{tab:budget}
  \small
  \begin{tabular}{lccc}
    \toprule
    Optimizer & GPT & CIFAR-10 & SST-2 \\
    \midrule
    \BudgetRows
    \bottomrule
  \end{tabular}
\end{table}

\begin{figure}[t]
  \centering
  \begin{tikzpicture}
    \begin{axis}[width=0.55\linewidth, height=5cm, xlabel={training step}, ylabel={validation loss},
      ymin=1.4, ymax=2.8, legend pos=outer north east, legend style={font=\scriptsize, draw=none},
      tick label style={font=\scriptsize}, label style={font=\small}, grid=major, grid style={gray!20},
      /pgf/number format/1000 sep={,}]
      \addplot[mark=o, gray, thick] coordinates {\CurveAdamDef}; \addlegendentry{AdamW, $\lambda=\GptAdamDefWd$}
      \addplot[mark=square, orange!80!black, thick] coordinates {\CurveAdam}; \addlegendentry{AdamW, $\lambda=\GptAdamWd$}
      \addplot[mark=triangle, red!60!black, thick] coordinates {\CurveInf}; \addlegendentry{per-tensor, $\tau=\infty$}
      \addplot[mark=diamond*, cyan!60!black, thick] coordinates {\CurveTen}; \addlegendentry{GaussW, per-tensor}
    \end{axis}
  \end{tikzpicture}
  \caption{Validation loss of the character-level GPT (mean of \NSeeds{} seeds). Every curve is the setting with the
  best final loss for that method and weight decay: AdamW at GaussW's weight decay $\lambda=\GptAdamDefWd$ (learning
  rate \GptAdamDefLr) and at its tuned $\lambda=\GptAdamWd$ (learning rate \GptAdamLr), the optimizer without the
  Gaussian, and per-tensor GaussW. At its best learning rate AdamW does not overfit with either weight decay; at
  learning rates of \GptAdamOverfitLr{} and above it overfits for every weight decay tried. Without the Gaussian the
  optimizer overfits at its best setting.}
  \label{fig:gpt}
\end{figure}
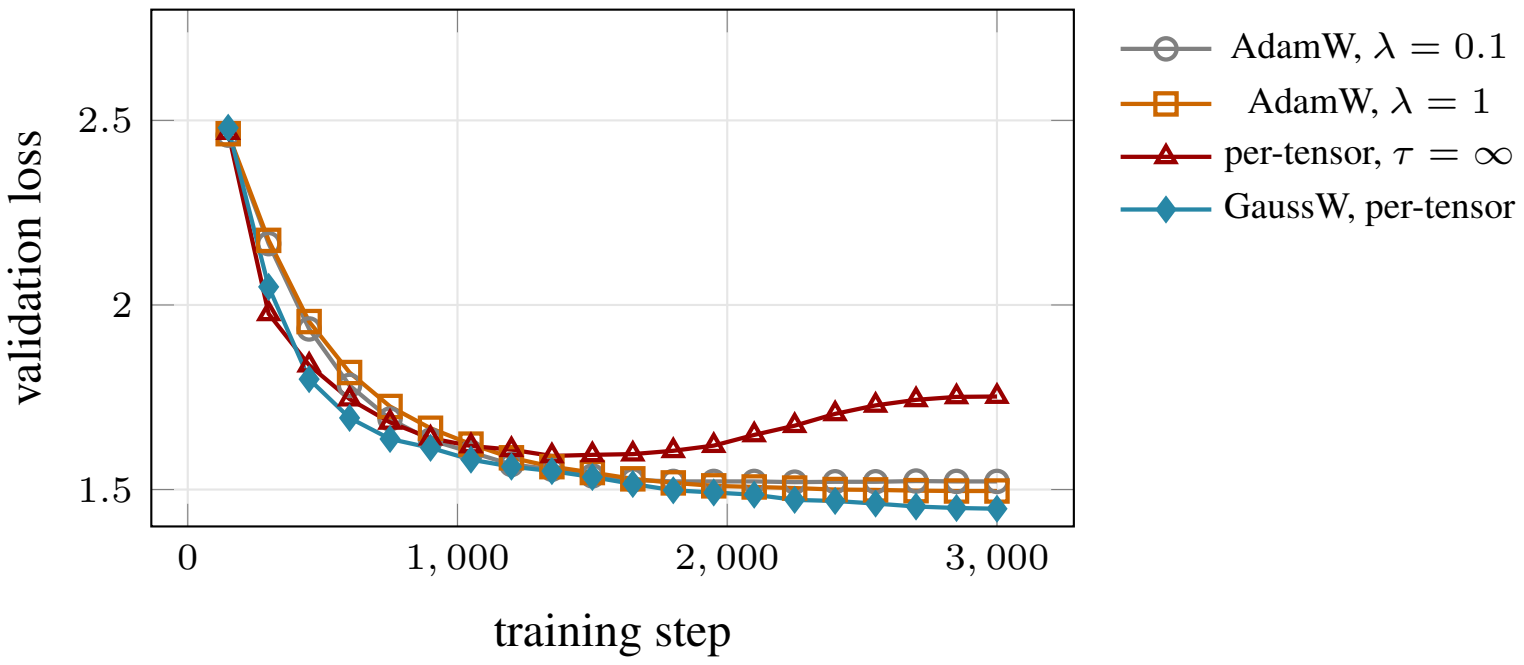

\subsection{Training from scratch}
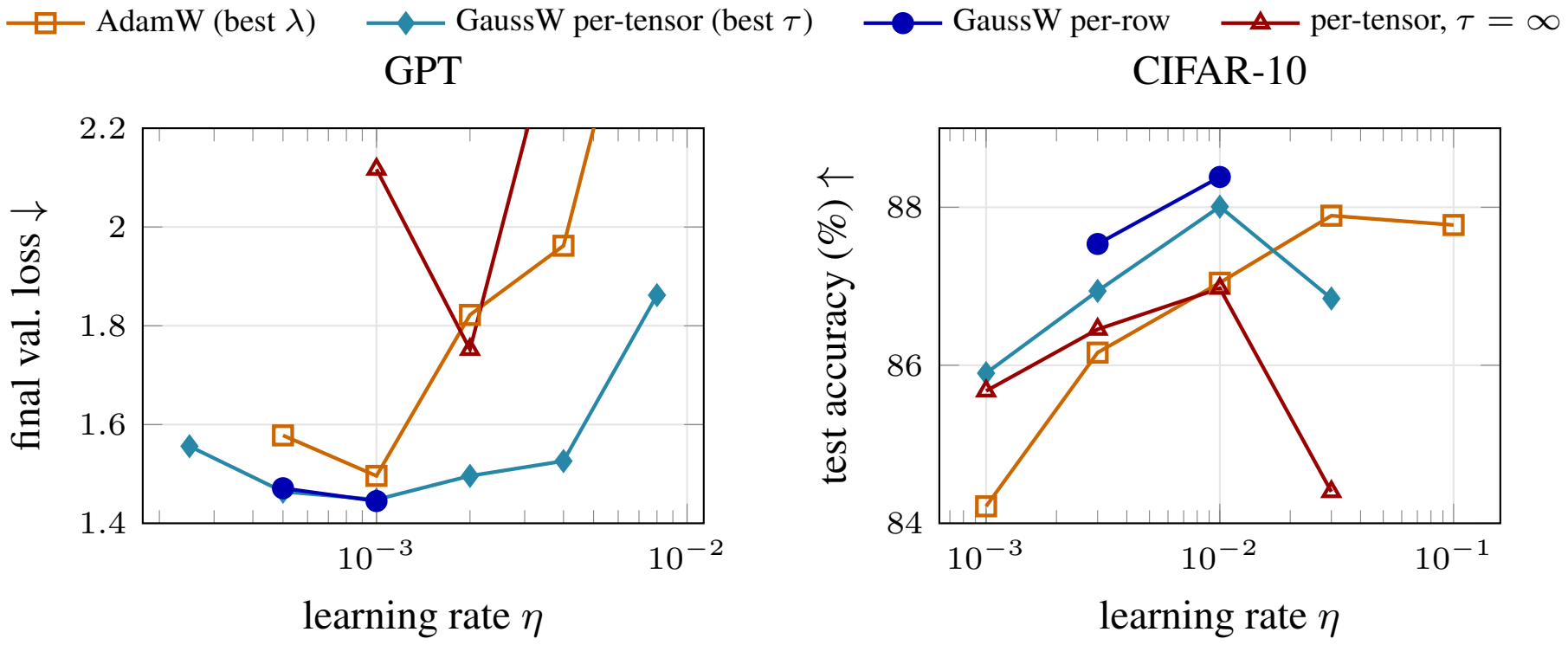
\begin{figure}[t]
  \centering
  \begin{tikzpicture}
  \begin{groupplot}[group style={group size=2 by 1, horizontal sep=18mm}, gw, width=0.42\linewidth, height=4.6cm,
      xmode=log, xlabel={learning rate $\eta$}]
    \nextgroupplot[title={GPT}, ylabel={final val.\ loss $\downarrow$}, ymin=1.4, ymax=2.2,
      legend columns=4, legend style={at={(1.15,1.18)}, anchor=south, /tikz/every even column/.append style={column sep=3mm}}]
      \addplot[adam] coordinates {\SweepGptAdam}; \addlegendentry{AdamW (best $\lambda$)}
      \addplot[ten] coordinates {\SweepGptTen}; \addlegendentry{GaussW per-tensor (best $\tau$)}
      \addplot[row] coordinates {\SweepGptRow}; \addlegendentry{GaussW per-row}
      \addplot[inf] coordinates {\SweepGptInf}; \addlegendentry{per-tensor, $\tau=\infty$}
    \nextgroupplot[title={CIFAR-10}, ylabel={test accuracy (\%) $\uparrow$}, ymin=84, ymax=89]
      \addplot[adam] coordinates {\SweepCfAdam}; \addplot[ten] coordinates {\SweepCfTen};
      \addplot[row] coordinates {\SweepCfRow}; \addplot[inf] coordinates {\SweepCfInf};
  \end{groupplot}
  \end{tikzpicture}
  \caption{Learning-rate sensitivity: best mean final metric at each learning rate over the method's other
  hyperparameters (mean of \NSeeds{} seeds; points off the axes are worse). AdamW is also maximised over $\lambda$ on
  the GPT and GaussW over $\tau$, so each curve is an upper envelope. Per-row GaussW was run only near the per-tensor
  optimum.}
  \label{fig:lr}
\end{figure}

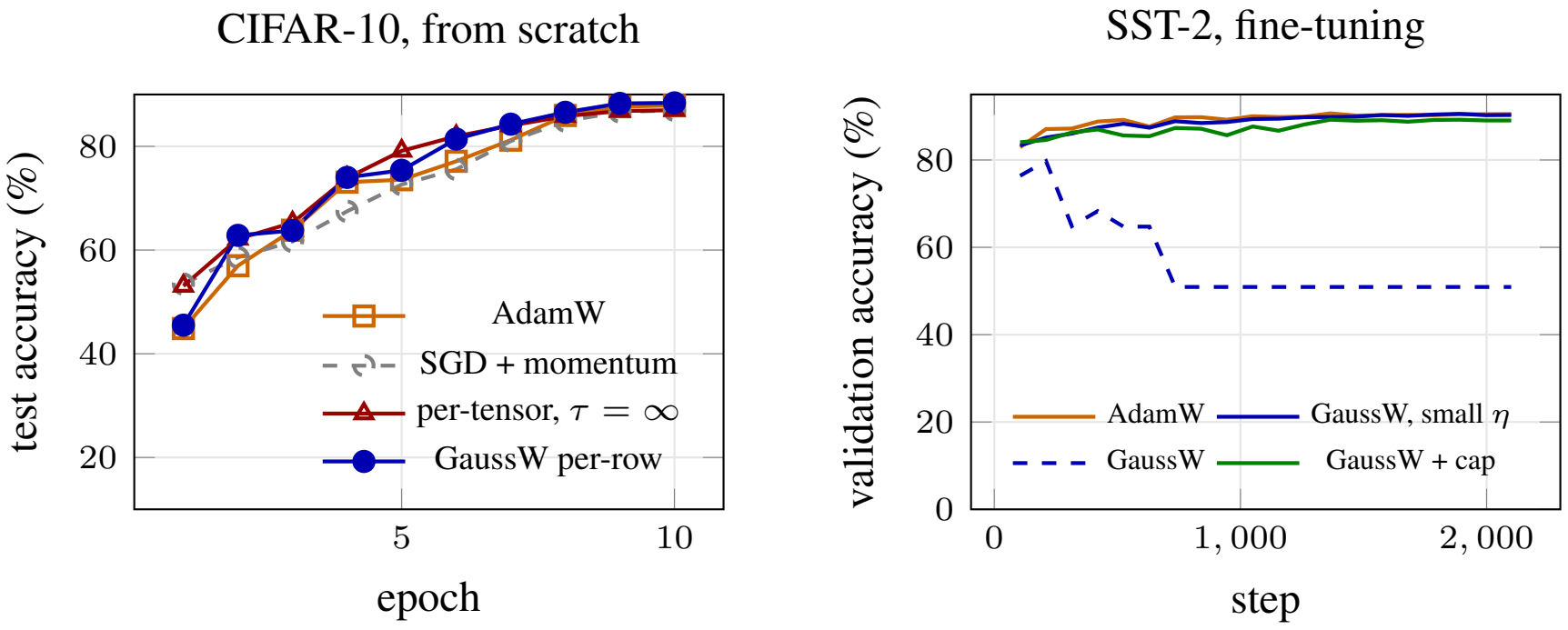
\begin{figure}[t]
  \centering
  \begin{tikzpicture}
  \begin{groupplot}[group style={group size=2 by 1, horizontal sep=18mm}, gw, width=0.42\linewidth, height=4.6cm]
    \nextgroupplot[title={CIFAR-10, from scratch}, xlabel={epoch}, ylabel={test accuracy (\%)}, ymin=10, ymax=90,
      legend pos=south east]
      \addplot[adam] coordinates {\CfCurveAdam}; \addlegendentry{AdamW}
      \addplot[sgd] coordinates {\CfCurveSgd}; \addlegendentry{SGD + momentum}
      \addplot[inf] coordinates {\CfCurveInf}; \addlegendentry{per-tensor, $\tau=\infty$}
      \addplot[row] coordinates {\CfCurveRow}; \addlegendentry{GaussW per-row}
    \nextgroupplot[title={SST-2, fine-tuning}, xlabel={step}, ylabel={validation accuracy (\%)}, ymin=0, ymax=95,
      legend style={at={(0.5,0.03)}, anchor=south, font=\tiny}, legend columns=2, /pgf/number format/1000 sep={,}]
      \addplot[adam, mark=none] coordinates {\SstCurveAdam}; \addlegendentry{AdamW}
      \addplot[row, mark=none] coordinates {\SstCurveRow}; \addlegendentry{GaussW, small $\eta$}
      \addplot[row, mark=none, dashed] coordinates {\SstCurveRowDiv}; \addlegendentry{GaussW}
      \addplot[clip] coordinates {\SstCurveClip}; \addlegendentry{GaussW + cap}
  \end{groupplot}
  \end{tikzpicture}
  \caption{Left: CIFAR-10 test accuracy per epoch at each optimizer's best setting. Right: SST-2 fine-tuning of
  DistilBERT with per-row GaussW. At AdamW's best learning rate \SstAdamLr{} GaussW first learns, then collapses to
  chance (dashed); at a smaller learning rate (\SstRowLr) it tracks AdamW; with the step cap (green) it stays stable
  at \SstAdamLr. Means of \NSeeds{} seeds.}
  \label{fig:curves}
\end{figure}

\Cref{tab:main,fig:gpt} show the main results, \cref{fig:lr} the sensitivity to the learning rate and
\cref{fig:curves} (left) the CIFAR-10 learning curves. We report differences to AdamW with 95\% Welch confidence
intervals; with \NSeeds{} seeds per arm these intervals are wide.

\textbf{GPT.} AdamW's best final loss is \GptAdam{} $\pm$ \GptAdamSd{} ($\lambda=\GptAdamWd$, learning rate
\GptAdamLr); at GaussW's weight decay $\lambda=\GptAdamDefWd$ it reaches \GptAdamDef{}. Over all of AdamW's settings
and all evaluation steps, the lowest validation loss is \GptAdamEarlyStop{}, so early stopping would not close the gap.
Per-tensor GaussW reaches \GptTen{} $\pm$ \GptTenSd{} (difference \DGptTen{}, CI \DGptTenCI{}). The per-row variant
(\GptRow) and the step cap (\GptClip) are also better than AdamW (\DGptRowCI{} and \DGptClipCI{}).
Because the GPT overfits at most learning rates, we cannot separate better optimisation from implicit regularisation;
we did not record training loss.

\textbf{CIFAR-10.} Per-tensor GaussW (\CfTen\% $\pm$ \CfTenSd) and AdamW (\CfAdam\% $\pm$ \CfAdamSd) are tied
(difference \DCfTen{}, CI \DCfTenCI{}). Per-row GaussW reaches \CfRow\% $\pm$ \CfRowSd{} and per-row with the cap
\CfClip\%; their intervals (\DCfRowCI{}, \DCfClipCI{}) exclude zero, but these two variants were tuned at fewer
learning rates with the best one at the edge (\cref{tab:budget}), and the gain is under one point. We therefore do not
claim a robust improvement over AdamW on CIFAR-10.
AdamW's weight decay was not tuned on this task.

\textbf{Ablation: the Gaussian.} The ablation changes only $\tau$, at matched normalisation, weight decay and
learning rate. On the GPT, per-tensor GaussW beats the same optimizer without the Gaussian at \AblGptWins{} of
\AblGptN{} shared learning rates (\AblGptLoLr{} to \AblGptHiLr); on CIFAR-10 at \AblCfWins{} of \AblCfN{} (\AblCfLoLr{}
to \AblCfHiLr). At their best settings the gap is \GptTen{} against \GptInf{} and \CfTen\% against \CfInf\%. The
ablation's grid on the GPT starts at \AblGptInfLoLr{}, where it already overfits (\cref{fig:gpt}), so a smaller
learning rate might narrow the GPT gap; GaussW's own grid also includes $\tau=2$ settings that the ablation does not
need. Normalised momentum without the Gaussian is also worse than SGD with momentum (\GptSgd{}, \CfSgd\%).
Placing the multiplier on AdamW instead (``Gaussian multiplier on AdamW'', two buffers, $\lambda=\GptGaWdNote$,
$\tau\in\{1,2\}$) gives \GptGa{} on the GPT against \GptAdamDef{} for AdamW at the same weight decay, but \CfGa\% on
CIFAR-10, below AdamW, with its best learning rate at the top of its grid.

The best $\tau$ differs between tasks ($\tau=\GptTenTau$ on the GPT, $\tau=\CfTenTau$ on CIFAR-10), and for
per-tensor GaussW the other value is clearly worse on each task; $\tau$ must be tuned like the learning rate.

\begin{table}[t]
  \centering
  \caption{GPT weights at the end of training (mean of \NSeeds{} seeds): mean excess kurtosis over weight matrices,
  largest weight z-score, and the increase in validation loss under round-to-nearest 4-bit per-channel quantization.
  At initialisation (PyTorch's default uniform initialisation) the excess kurtosis is $-1.2$ and $\max|z|=\sqrt3\approx1.7$.}
  \label{tab:quant}
  \small
  \begin{tabular}{lccc}
    \toprule
    Optimizer & kurtosis & max $|z|$ & 4-bit loss increase \\
    \midrule
    AdamW, $\lambda=\GptAdamDefWd$ & \QAdamDefKurt & \GptAdamDefZ & \QAdamDefGap \\
    AdamW, $\lambda=\GptAdamWd$ & \QAdamKurt & \GptAdamZ & \QAdamGap \\
    Per-tensor, $\tau=\infty$ & \QInfKurt & \GptInfZ & \QInfGap \\
    GaussW, per-tensor & \QTenKurt & \GptTenZ & \QTenGap \\
    GaussW, per-row & \QRowKurt & \GptRowZ & \QRowGap \\
    \bottomrule
  \end{tabular}
\end{table}

\subsection{Weight outliers and quantization}
\label{sec:quant}
GaussW's weights stay close to the shape of their initialisation (\cref{tab:quant}). Linear layers start from a
uniform distribution, with excess kurtosis $-1.2$ and $\max|z|=\sqrt3$; after training, GaussW's excess kurtosis is
still about $-1.2$, while AdamW's rises to \QAdamDefKurt{} and \QAdamKurt. Outliers do grow under GaussW, from
$\sqrt3$ to \GptTenZ{} (per-tensor), but less than under AdamW (\GptAdamDefZ{} and \GptAdamZ) or without the
Gaussian (\GptInfZ). On CIFAR-10 the largest z-score is \CfTenZ{} for per-tensor GaussW against \CfAdamZ{} for AdamW.
Under 4-bit quantization the GPT trained with per-tensor GaussW loses \QTenGap{} in loss, against \QAdamGap{} for tuned
AdamW. The same pattern holds in the \CgSeeds{}-seed confirmation on the test split (\cref{sec:confirm}): per-row GaussW
keeps excess kurtosis at \CgQGwKurt{} and $\max|z|$ at \CgQGwZ{} with a 4-bit loss increase of \CgQGwGap{}, compared
with kurtosis \CgQAwKurt{}, $\max|z|$ \CgQAwZ{} and 4-bit increase \CgQAwGap{} for AdamW (and \CgQNgGap{} without the
Gaussian, $\max|z|$ \CgQNgZ{}). Whether this persists in larger models trained to convergence, where weights move further
from initialisation, is open.

\subsection{Pre-registered confirmation}
\label{sec:confirm}
The numbers above select each method's setting on the reported metric, so they are optimistic. We therefore ran a
confirmation whose rules were written down before the runs (\href{https://github.com/mirfan899/gaussw-optimizer/blob/main/PROTOCOL.md}{\texttt{PROTOCOL.md}} in the code repository). Settings were
chosen on held-out data (10\% of the text held out from the GPT training split, i.e.\ 80\%--90\%, 5{,}000 training
images, 2{,}000 training sentences) by changing one
hyperparameter at a time around the base setting of each method (11 variants of GaussW and 7 of AdamW per task, one seed;
learning rate and weight decay got the same number of variants for both; the step cap was not in the candidate pool).
Per-row momentum normalisation won on all three tasks in held-out selection and therefore entered the confirmation for
GaussW (GPT: lr \CgGptGwLr, $\lambda=\CgGptGwWd$, $\tau=\CgGptGwTau$; CIFAR-10: lr \CgCfGwLr,
$\lambda=\CgCfGwWd$, $\tau=\CgCfGwTau$; SST-2: lr \CgSstGwLr, $\lambda=\CgSstGwWd$, $\tau=\CgSstGwTau$), against
AdamW (GPT: lr \CgGptAwLr, $\lambda=\CgGptAwWd$; CIFAR-10: lr \CgCfAwLr, $\lambda=\CgCfAwWd$; SST-2:
lr \CgSstAwLr, $\lambda=\CgSstAwWd$). Each method was then run at its chosen setting with
\CgSeeds{} fresh seeds (seeds 1--3, then 4--8, which were added under the same rules and pooled whatever they showed), and the test metric was scored once. SGD with momentum uses the best learning rate of a small
held-out grid; on CIFAR-10 and SST-2 that rate is at the edge of the grid, so SGD may be under-tuned. A claim that GaussW beats a
method was allowed only if the 95\% interval of the paired difference excludes zero.

\begin{table}[t]
  \centering
  \caption{Confirmation (mean $\pm$ sample std over \CgSeeds{} fresh seeds; test metric scored once). The last two
  columns are GaussW minus the optimizer named, with the 95\% $t$-interval of the paired difference; for the GPT a negative
  difference favours GaussW.}
  \label{tab:confirm}
  \small
  \setlength{\tabcolsep}{2.5pt}
  \begin{tabular}{lccccc}
    \toprule
    Task & GaussW & AdamW & SGD & GaussW $-$ AdamW & GaussW $-$ SGD \\
    \midrule
    \ConfRows
    \bottomrule
  \end{tabular}
\end{table}

\begin{figure}[t]
  \centering
  \begin{tikzpicture}
    \begin{groupplot}[gw, group style={group size=3 by 1, horizontal sep=0.6cm}, width=0.36\linewidth, height=3.4cm,
      ymin=0.4, ymax=2.6, ytick={1,2}, ymajorgrids=false, xlabel style={font=\scriptsize}, scaled x ticks=false]
      \nextgroupplot[title={GPT loss (nats)}, yticklabels={vs AdamW, vs SGD}, xlabel={advantage of GaussW}]
        \draw[gray, dashed] (axis cs:0,0.4) -- (axis cs:0,2.6);
        \addplot[only marks, mark=*, blue!70!black, error bars/.cd, x dir=both, x explicit] coordinates {\CgPlotGptAw \CgPlotGptSg};
      \nextgroupplot[title={CIFAR-10 (points)}, yticklabels={}, xlabel={advantage of GaussW}]
        \draw[gray, dashed] (axis cs:0,0.4) -- (axis cs:0,2.6);
        \addplot[only marks, mark=*, blue!70!black, error bars/.cd, x dir=both, x explicit] coordinates {\CgPlotCfAw \CgPlotCfSg};
      \nextgroupplot[title={SST-2 (points)}, yticklabels={}, xlabel={advantage of GaussW}]
        \draw[gray, dashed] (axis cs:0,0.4) -- (axis cs:0,2.6);
        \addplot[only marks, mark=*, blue!70!black, error bars/.cd, x dir=both, x explicit] coordinates {\CgPlotSstAw \CgPlotSstSg};
    \end{groupplot}
  \end{tikzpicture}
  \caption{Confirmation: advantage of GaussW over AdamW and over SGD with momentum (positive = GaussW better; for the GPT
  the sign of the loss difference is flipped), with 95\% intervals over \CgSeeds{} seeds. A claim is allowed only when the
  interval does not cross the dashed line.}
  \label{fig:confirm}
\end{figure}
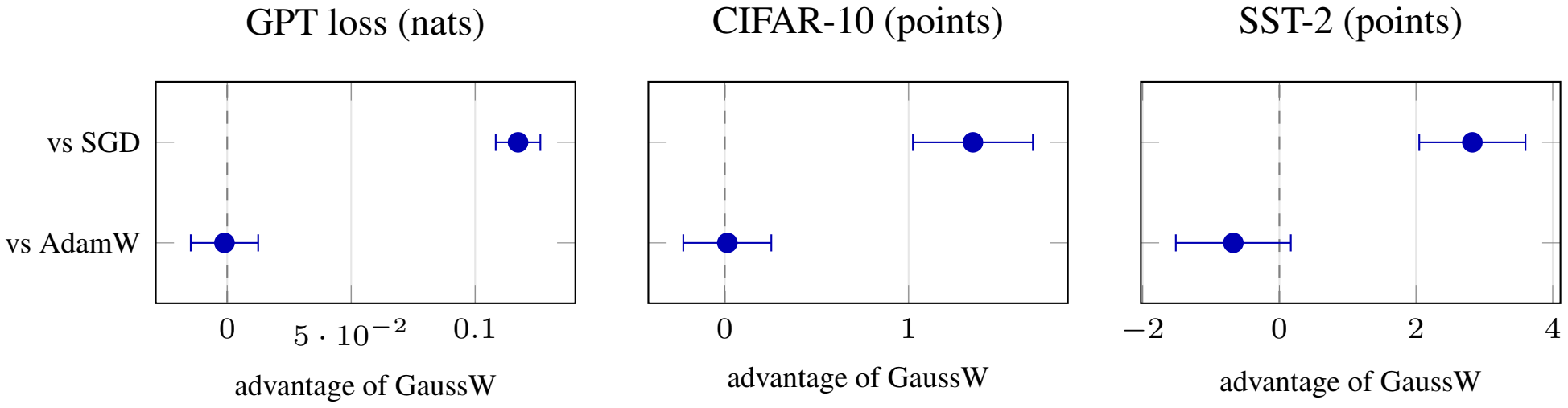

\Cref{tab:confirm,fig:confirm} do not reproduce an advantage over AdamW. The interval of the difference includes zero on all
three tasks, and on SST-2 the point estimate favours AdamW (\CgSstDAw{}, CI \CgSstDAwCI), with AdamW's seeds spread over
\CgSstAwSd{} points. The small advantage of the exploratory GPT and CIFAR-10 results (\DGptTen{} and \DCfTen{}) is
therefore within what the selection on the test metric can produce. Against SGD with momentum the interval excludes zero on all
three tasks (GPT \CgGptDSgCI, CIFAR-10 \CgCfDSgCI, SST-2 \CgSstDSgCI), subject to the SGD grid caveat above. With \CgSeeds{}
seeds the intervals are narrow on the GPT (\CgGptDAwCI) and CIFAR-10 (\CgCfDAwCI{} points), so there GaussW matches AdamW to within
these margins; on SST-2 (\CgSstDAwCI{} points) the interval is wider and leans towards AdamW.

\paragraph{Without the Gaussian.} A second pre-registered test runs GaussW at exactly its chosen setting with $\tau=\infty$
(no Gaussian, i.e.\ per-row normalised momentum SGD), the only change, at the same \CgNgN{} seeds. Removing the Gaussian is
worse on the GPT (\CgGptNg{} against \CgGptGw; GaussW minus ablation \CgGptDNg, CI \CgGptDNgCI) and on CIFAR-10
(\CgCfDNg{} points, CI \CgCfDNgCI), and makes no significant difference on SST-2 (\CgSstDNg{}, CI \CgSstDNgCI). This tests the
Gaussian at GaussW's tuned setting, not normalised momentum at its own best setting, which the exploratory ablation covers.

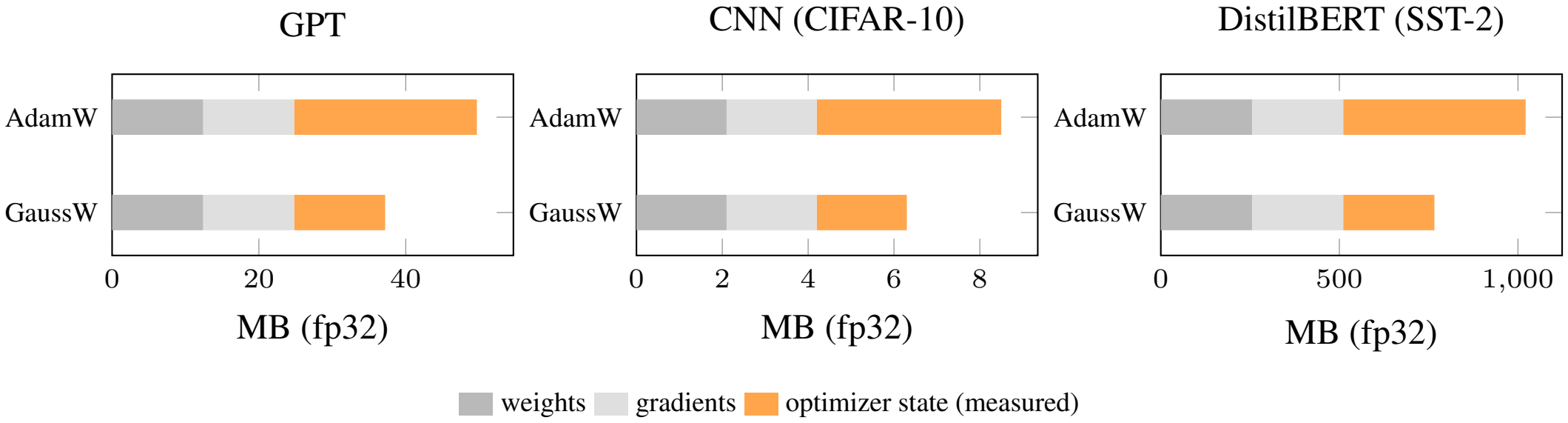
\begin{figure}[t]
\centering
\begin{tikzpicture}
\begin{groupplot}[group style={group size=3 by 1, horizontal sep=1.1cm}, gw, width=0.37\textwidth, height=3.2cm,
  xbar stacked, /pgf/bar width=9pt, xmin=0, symbolic y coords={GaussW,AdamW}, ytick=data, enlarge y limits=0.45,
  xlabel={MB (fp32)}, grid=none, every axis plot/.append style={draw=none, mark=none}]
\nextgroupplot[title={GPT}]
\addplot[fill=gray!55] coordinates {(\MemGptParams,AdamW) (\MemGptParams,GaussW)};
\addplot[fill=gray!25] coordinates {(\MemGptParams,AdamW) (\MemGptParams,GaussW)};
\addplot[fill=orange!70] coordinates {(\MemGptAw,AdamW) (\MemGptGw,GaussW)};
\nextgroupplot[title={CNN (CIFAR-10)}]
\addplot[fill=gray!55] coordinates {(\MemCfParams,AdamW) (\MemCfParams,GaussW)};
\addplot[fill=gray!25] coordinates {(\MemCfParams,AdamW) (\MemCfParams,GaussW)};
\addplot[fill=orange!70] coordinates {(\MemCfAw,AdamW) (\MemCfGw,GaussW)};
\nextgroupplot[title={DistilBERT (SST-2)}, legend to name=memleg, legend columns=3,
  legend style={font=\scriptsize, draw=none}, legend image code/.code={\draw[#1, draw=none] (0cm,-0.1cm) rectangle (0.3cm,0.1cm);}]
\addplot[fill=gray!55] coordinates {(\MemSstParams,AdamW) (\MemSstParams,GaussW)};
\addplot[fill=gray!25] coordinates {(\MemSstParams,AdamW) (\MemSstParams,GaussW)};
\addplot[fill=orange!70] coordinates {(\MemSstAw,AdamW) (\MemSstGw,GaussW)};
\legend{weights, gradients, optimizer state (measured)}
\end{groupplot}
\end{tikzpicture}\\[2pt]
\pgfplotslegendfromname{memleg}
\caption{Static training memory per model in fp32: weights, gradients and the optimizer state. The optimizer state is
measured (\texttt{mem\_measure.py}); weights and gradients are the parameter count times 4 bytes. GaussW keeps one buffer
where AdamW keeps two, so its static memory is three quarters of AdamW's. Activations and peak GPU memory are not
included.}
\label{fig:memory}
\end{figure}

\paragraph{Optimizer state and memory footprint (\cref{fig:memory}).} We measured the bytes of the per-parameter tensors each optimizer keeps
after one step (\texttt{mem\_measure.py}, float32). AdamW holds \MemGptAw{} MB for the \MemGptParams{} MB GPT,
\MemCfAw{} MB for the \MemCfParams{} MB CNN and \MemSstAw{} MB for DistilBERT (\MemSstParams{} MB of weights); GaussW
holds \MemGptGw{}, \MemCfGw{} and \MemSstGw{} MB, as SGD with momentum does, with zero extra persistent state for
per-row normalisation (optional running weight statistics, an unused ablation here, would add only $O(\text{rows})$ scalars).
Including weights and gradients, halving the optimizer state reduces total static memory from $4P$ to $3P$ parameters
($-25\%$) in fp32 training, or from $16P$ to $12P$ bytes ($-25\%$ static memory) in standard bf16/fp16 mixed-precision
training if fp32 master weights are retained for numerical precision of $z_i$ and small outward updates. Because
activations and transient step buffers in unfused PyTorch also contribute to peak allocation, total training memory
savings will be smaller when activations dominate; we did not measure GPU peak memory or wall-clock time.

\subsection{A language model without overfitting, and a variant}
\label{sec:variant}
\paragraph{One-pass language model.} The GPT task overfits, so a tie there cannot separate optimisation from
regularisation. After the confirmation we therefore added a fourth task, again with rules written down before the runs:
the same GPT, at byte level, trained on TinyStories~\citep{eldan2023tinystories} for 4{,}000 steps of 64 sequences of
length 256, about 65.5M characters, each seen once. No example is repeated, so training and test loss agree and a lower
loss means faster learning. Settings are chosen on the next 2M training characters, and the test metric is the loss on
the first 2M characters of the TinyStories validation split, scored once. AdamW and GaussW (per-row normalisation,
$\tau=1$ and $\lambda=0.1$ as on the GPT) were tuned on the same grid of four learning rates with one seed and then run
on seeds 1--\TwLmN.

On this task AdamW is better than GaussW: test loss \TwLmAw{} against \TwLmP{}, paired difference GaussW minus AdamW
\TwLmDAw{} with 95\% interval \TwLmDAwCI{} over \TwLmN{} seeds. The training losses are \TwLmAwTrain{} and \TwLmPTrain,
so the gap is in fitting the data, not in generalisation. AdamW's chosen learning rate (\TwLmAwLr) was the largest of
its grid, so its result here is, if anything, pessimistic for AdamW.

\paragraph{The prenorm-MAD variant.} We then looked for a version of GaussW that closes this gap. Three prototypes
(a smooth step cap, gradient pre-normalisation, and a factored second moment under the momentum) were each run on all
four tasks with eight seeds, and two further options were screened on one seed; all of them remained behind AdamW on the
language model. A family of \ThFamN{} settings built on pre-normalisation
(z-scores per tensor or per row, standard deviation or median absolute deviation, $\tau\in\{1,2\}$, three learning
rates) was then compared on the language model's held-out loss with one seed, next to \ThAwN{} AdamW settings. The
family's best member defines the variant tested below, which we call the \emph{prenorm-MAD variant}. It differs from
per-row GaussW in two main ways. \emph{Pre-normalisation:} the gradient is divided by its per-row RMS before it enters
the momentum, $M_t=\beta M_{t-1}+(1-\beta)\,G_t/(\RMS_{\mathcal{G}}(G_t)+\epsilon)$, so that a single batch with a large
gradient cannot dominate $M_t$; the momentum is still normalised as in \cref{eq:dir}. \emph{MAD z-scores:} the z-score
uses the median and the median absolute deviation of the tensor, $z_i=(w_i-\operatorname{med}W)/(1.4826\,\operatorname{MAD}W)$,
which a few outlying weights cannot inflate, and ``outward'' means away from the median. In addition, the multiplier
$s$ is divided by its mean over the tensor, and biases and normalisation parameters get no Gaussian. Because this variant
was picked from a \ThFamN-member family on one seed and one task, the selection is optimistic, and it needed a test on fresh seeds.

\paragraph{Second confirmation.} That test was fixed in advance in the same protocol file. On each of the four tasks we ran
AdamW, GaussW at its confirmation setting (not re-tuned), the variant, and the variant with $\tau=\infty$ as the only
change, on \FoSeeds{} new seeds (9--16), with the test metric scored once; results from seeds 1--8 are not pooled with these. The variant's
learning rate was chosen on held-out data from three values per task (one seed; $\tau$ and $\lambda$ as for GaussW). AdamW kept its earlier held-out
choice, and its grid was extended by one step beyond each edge that choice had been on (weight decay on the GPT and
SST-2, learning rate on CIFAR-10, weight decay and $\beta_2$ on the language model); the earlier choice won on every
task. The primary outcome is the paired difference variant minus AdamW per task, and the rule for success was that
its 95\% interval excludes zero in the variant's favour on at least one task and against it on none.

\begin{table}[t]
  \centering
  \caption{Second confirmation (means over \FoSeeds{} fresh seeds, 9--16; test metric scored once). ``GaussW'' is the
  optimizer of \cref{tab:confirm} at the same settings; ``variant'' is the prenorm-MAD variant and ``no Gauss.''\ the
  variant with $\tau=\infty$. The last two columns are paired differences with 95\% $t$-intervals; for the two losses
  a positive difference means that the variant is worse.}
  \label{tab:variant}
  \footnotesize
  \setlength{\tabcolsep}{1.5pt}
  \begin{tabular}{lcccccc}
    \toprule
    Task & AdamW & GaussW & variant & no Gauss. & variant $-$ AdamW & variant $-$ no Gauss. \\
    \midrule
    \FoRows
    \bottomrule
  \end{tabular}
\end{table}

\Cref{tab:variant} shows that the rule is not met. The variant is better than AdamW on CIFAR-10 (\FoCfDAw{} points,
interval \FoCfDAwCI), worse than AdamW on the GPT (\FoGptDAw, \FoGptDAwCI) and on the language model (\FoLmDAw,
\FoLmDAwCI), and tied with it on SST-2 (\FoSstDAw{} points, \FoSstDAwCI). On the language model the variant
roughly halves the gap of GaussW to AdamW (variant minus GaussW \FoLmDP, \FoLmDPCI) but does not close it, and the training
losses have the same order (AdamW \FoLmAwTrain, variant \FoLmCTrain, GaussW \FoLmPTrain). Removing the Gaussian makes the
variant worse on the GPT, on CIFAR-10 and on the language model (last column), and makes no difference on SST-2, so
the CIFAR-10 gain over AdamW can be attributed to the Gaussian multiplier. That gain is \FoCfDAw{} points, under one
point of accuracy.

Three cautions apply. The four primary intervals are not corrected for multiplicity. The variant's chosen learning
rate is the smallest of its three values on the GPT (\FoGptCLr) and on CIFAR-10 (\FoCfCLr), so it may be under-tuned
there, which could account for part of its loss on the GPT. And in secondary comparisons, which the protocol
treats as descriptive, GaussW itself is behind AdamW on these seeds not only on the language model (\FoLmPDAw,
\FoLmPDAwCI) but also on the GPT (\FoGptPDAw, \FoGptPDAwCI) and on SST-2 (\FoSstPDAw{} points, \FoSstPDAwCI), with
CIFAR-10 tied (\FoCfPDAwCI): the tie with AdamW of \cref{tab:confirm} on the GPT and SST-2 was not repeated on the
new seeds. The median-based statistics also cost time: on SST-2 a run of the variant took \FoSstCSlow{} times as long as
the same run without the Gaussian.

\subsection{Fine-tuning}
\label{sec:finetune}
Fine-tuning is where GaussW without a step cap falls short (\cref{fig:curves}, right). With per-tensor normalisation
it reaches only \SstTen\% on SST-2; per-row normalisation raises this to \SstRow\% (AdamW: \SstAdam\%), because only a
few rows of the embedding table receive gradients in each batch, and normalising over the whole table inflates their
steps. Even per-row, GaussW is stable only at learning rates below AdamW's best, and its best learning rate
(\SstRowLr) is the smallest in its grid; at \SstDivLr{} it diverges to chance accuracy. Without the Gaussian the
picture is the same (per-tensor \SstInf\%, per-row \SstInfRow\%), so the Gaussian neither causes nor cures this; moreover,
pretrained DistilBERT already contains heavy-tailed weights (confirmation mean kurtosis \CgSstQGwKurt{} and
$\max|z|=\CgSstQGwZ$), which inflates $\sigW$ and weakens Gaussian damping on moderate coordinates. Our
explanation for the divergence is the per-coordinate step bound of \cref{sec:method}: fine-tuning gradients are concentrated on few
coordinates, which can then move by up to $\eta_t\sqrt{|\mathcal{G}|}$.

The step cap tests this explanation. With it, per-row GaussW reaches \SstClip\% $\pm$ \SstClipSd{} (difference to
AdamW \DSstClip{}, CI \DSstClipCI) and stays stable at AdamW's best learning rate \SstDivOneLr{} (\SstClipAtAdamLr\%);
at \SstClipDivLr{} some runs still diverge. The best cap differs between tasks ($c=\SstClipCap$ on SST-2,
$c=\GptClipCap$ on the GPT and CIFAR-10), so it adds a hyperparameter. On the GPT and CIFAR-10 it does not hurt
(\GptClip{} and \CfClip\%), but there it was run only at the per-row optimum.

\section{Limitations}
The models are small (a 3M-parameter GPT, a CNN and DistilBERT), the GPT task overfits, and each number is a mean
over only \NSeeds{} seeds, so most confidence intervals are wide. In the exploratory tables, hyperparameters including $\tau$ and $c$ were
selected on the reported validation and test sets; only the confirmations (\cref{sec:confirm,sec:variant}) select on held-out data. The first finds no significant difference
from AdamW on three tasks. On the one-pass language model, the only task without overfitting, AdamW is better than
GaussW and better than the prenorm-MAD variant, and we have no version of GaussW that matches AdamW there. The variant
was reached after three prototypes and a \ThFamN-member family had been tried; its one gain over AdamW (CIFAR-10) is under
one point and is one of four uncorrected intervals, and it is worse than AdamW on the GPT, where its learning rate lay
at the edge of a three-value grid. On the second set of seeds GaussW itself was behind AdamW on the GPT and SST-2, so its tie
with AdamW on those tasks is not established. Tuning budgets differ between methods (\cref{tab:budget}): AdamW's
weight decay was tuned only on the GPT, GaussW's $\tau$ on the GPT and CIFAR-10, and the per-row and capped variants were run at
few learning rates. Several best settings lie at the edge of their grids. We report the measured persistent size of the optimizer state in
float32 and analytical static memory breakdowns, not GPU peak training memory (which includes activations and transient
step buffers) or wall-clock time. GaussW has not been tested on large language models, where both the memory saving and the effect on
quantization would matter most. Without the step cap, fine-tuning is unreliable at the learning rates AdamW prefers.

\section{Conclusion}
GaussW sets each weight's step size from where the weight sits in its tensor's distribution, on top of normalised
momentum with a single buffer. When training from scratch, the Gaussian multiplier improves normalised momentum SGD at
every learning rate we tried; in fine-tuning it makes no difference. Against AdamW, exploratory results favour per-tensor GaussW on a small, overfitting GPT and tie on CIFAR-10, but the
confirmation with held-out selection finds no significant difference on any of the three tasks, while GaussW beats SGD with
momentum and keeps half of AdamW's optimizer state; its weights keep a distribution close to their initialisation and quantize with a smaller loss increase. Fine-tuning needs a
per-coordinate step cap. On a one-pass language model, where a lower loss cannot come from regularisation, AdamW is better than GaussW, and a
prenorm-MAD variant chosen to close that gap reduces it but remains worse than AdamW there and on the GPT, while beating AdamW by
less than one point on CIFAR-10. We therefore do not have a version of GaussW that is better than AdamW overall. Equal tuning budgets, more seeds and larger models, including comparisons with Adam-mini and
Lion at matched memory, are needed before GaussW can be recommended over AdamW.

\bibliography{references}
\bibliographystyle{iclr2027_conference}

\end{document}